# Generated Reentry Data Carry a Flight-Plan Error Floor

**Hao Sun[1,2,†], Lianzhi Jin[1,2], Fei Yang[1,2,3], Honghao Yue[1,2]**

[1] Research Center of Aerospace Mechanism and Control, Harbin Institute of Technology
[2] Laboratory of Aerospace Embodied Intelligence Technology and Equipment, Harbin Institute of Technology
[3] Suzhou Research Institute of HIT
sunnice@hit.edu.cn
[†]Corresponding author.

## Abstract

Learned models are increasingly used to predict how a vehicle descends through the atmosphere from its state at entry. New architectures are compared on simulated trajectories, yet the share of their error that any algorithm could remove is rarely known. Here we compute this error limit for three classes of returning vehicle, using a simulator calibrated on 7 public flight records and checked against 9 others. With the entry state as the only input, the root-mean-square altitude error cannot fall below 3.41 km for a lifting body, 2.21 km for a winged vehicle, and 1.85 km for a booster stage. Given 100,000 training descents, five algorithms of very different types come within 5% of these limits. The limits are set mainly by the unknown flight plan. Supplying it removes 82%, 85%, and 99.6% of the error variance, whereas the ballistic coefficient, the lift-to-drag ratio, the air density, and a more exact entry state each remove less than 9%. For the lifting classes this contrast has a physical origin: feedback guidance compensates for uncertain vehicle and atmospheric parameters but follows the plan. On 11 real booster flights, the start and end times of the entry burn alone reduce the mean error from 2.34 to 0.50 km, consistent with the simulated limit of 0.52 km. Reporting the error limit with every model ranking, and seeking plan information before enlarging models, would make progress easier both to measure and to achieve.

## 1 Introduction

A vehicle returning from space meets the atmosphere at a certain speed and angle. From that moment its altitude history governs the loads it must carry and the heat it must absorb [1, 2], and it decides where the vehicle comes down. The entry state is often all that an observer has, so predicting the whole descent from this state is a natural task for a learned model. Public records of complete descents are few, however, and most predictors are trained on simulated trajectories [3, 4, 5, 6].

Learning under scarce measurements is common in space engineering, and recent studies indicate the factors that decide its success. In a study of deployment mechanisms, language models were distilled into a small student that reads life-test telemetry. The accuracy of a teacher did not predict the quality of its student, whereas the number of usable training rationales did [7]. In satellite vibration testing, direct forecasting by a large language model only matched linear extrapolation, while a small network with physical structure did much better from a few sweeps [8]. For laser welding, physics learned from simulation made up for a shortage of experiments [9]. Triboelectric sensor arrays give networks a view of facial muscle motion, from which the emotions of astronauts can be read [10], or of joint contact in a snake-like robot, from which the terrain of a lunar lava tube can be recognized [11]. In each case the knowledge and the signals supplied to the model mattered more than its size.

Trajectory prediction, by contrast, has concentrated on architecture. New networks are trained on simulated sets of, for example, 1,821 [4] or 6,825 trajectories [3] and are reported to be more accurate than earlier ones. Such rankings do not give the share of the error that any architecture could remove. Two vehicles can enter in the same state and descend differently, because they follow different flight plans or differ in shape and mass. A model that sees only the entry state must give both the same answer. The error that results is irreducible for this input [12, 13]. Unless its size is known, a gain of a few percent may be real progress or a fluctuation close to the floor.

The hidden difference that matters most is not obvious in advance. Drag depends on the ballistic coefficient and on air density, and studies of entry dispersion have concentrated on uncertainties of this kind [14, 15, 16]. Returning vehicles, however, are actively controlled. A lifting vehicle steers to follow a planned drag profile [17, 18], and a booster fires its engines on a schedule [19]. Feedback exists to suppress the effect of uncertain parameters. Shape memory alloy actuators, for instance, rely on it because their hysteresis and material parameters are hard to know exactly [20]. This suggests a hypothesis. If the same holds in reentry, uncertainty in the vehicle and the atmosphere should leave only a faint trace in the trajectory, and the plan that the controller follows should dominate the remaining error. Air traffic research supports this expectation. In one sample descent, telling the predictor what the aircraft intended to do reduced the vertical error from as much as 3.4 km to 0.05 km [21].

Testing this hypothesis requires care in evaluation. Descents differ in duration, and curves of unequal length are often aligned before they are compared [22], which removes the timing error from the score. Training and test data also tend to come from one simulator. Using the same equations to generate data and to invert them is known as the inverse crime [23, 24], and flaws in evaluation have led to overoptimistic conclusions in many fields that use machine learning [25, 26].

This paper identifies the quantity that sets the accuracy of a predicted descent once the entry state is given: the algorithm, the amount of training data, or the information available. We build a simulator for a lifting body, a winged vehicle, and a booster stage, set its parameters from 7 public flight records, and check it against 9 others. From each entry state we simulate many possible descents, and their spread gives the lowest error that any predictor with this input can reach. We then supply the hidden factors one at a time. The design follows the logic of multiplexed assays, in which every channel can be addressed and isolated on its own [27]. Finally, we repeat the test on 11 real booster flights whose burn times are public.

We find that accuracy is limited by information, and above all by the flight plan. The contributions are threefold.

- **A computable error limit.** The lowest reachable errors are 3.41, 2.21, and 1.85 km for the three classes. With 100,000 training descents, five algorithms of very different types come within 5% of these limits and differ from one another by at most 0.12 km.
- **The dominant factor.** Knowing the flight plan removes 82%, 85%, and 99.6% of the error variance, and every other single factor removes less than 9%. On the real flights, the burn times alone lower the mean error from 2.34 to 0.50 km.
- **Conditions under which algorithms matter.** Methods separate when training data are scarce or when the hidden factors are known. We show the effect of the scoring clock and of the assumed parameter ranges on the reported numbers, and recommend reporting the limit with every ranking.

# 2 Related Work

## 2.1 Learned trajectory prediction

Network designs for gliding reentry vehicles include a dual-channel bidirectional network that treats the trajectory as a multivariate time series [5], a Transformer with physical knowledge at its input and output [6], and a dual-branch network that combines temporal convolution, recurrence, and attention [4]. Another route is to infer where the vehicle is heading and to use this intention when predicting its control variables [3], which already treats intention as useful information. In landing and entry guidance, networks reproduce optimal commands [28] or map the flight state to the remaining range [29], and a survey covers spacecraft guidance more widely [30]. These studies concentrate on the predictor. The lowest error attainable with a given input is not their subject.

## 2.2 Entry guidance and uncertainty

Vehicles with lift follow a planned drag profile by changing the bank angle [17, 18], and later methods compute the trajectory on board [31]. Booster stages slow down with engine burns [19]. Uncertainty studies propagate errors in the initial state, ballistic coefficient, lift-to-drag ratio, and density through the dynamics [14], describe density as a random field [15, 16], or examine when and where an uncontrolled object comes down [32]. For a returning booster, a variance-based analysis ranked the initial flight-path angle, the aerodynamic coefficient, and the density, with the burn schedule fixed [33]. In the guided cases the plan is given, so it does not appear among the unknowns. This is the designer's point of view. An observer who sees only the entry state does not have the plan, and the order of importance changes, as the results below show.

## 2.3 Limits of prediction

Prediction error has a part caused by missing information and a part caused by the model and its training data [12, 34]. Whether an uncertainty counts as irreducible depends on whether the observer has a way to reduce it [13]. Limits of this kind have mostly been studied where the underlying process cannot be simulated. Mobile-phone records suggest that human mobility is predictable up to about 93% [35], and in a collaboration of 160 teams the best predictions of life outcomes were only slightly better than a simple benchmark [36]. For road users, a learned model of the uncertainty has been used to estimate lower bounds of the prediction error [37]. Reentry is a more favorable case, because the equations of motion are known and the hidden quantities can be redrawn. The limit can then be computed directly, and each hidden factor can be tested on its own. We are not aware of earlier work that computes this limit for a reentry descent and ranks the flight plan among the unknowns.

## 2.4 Learning from simulated data

Three strategies recur when real data are scarce. One is to pre-train on simulation and refine on experiments. In laser welding, multiphysics simulations gave a Bayesian network its prior before it was tuned on a small experimental set [9]. Another is to randomize the simulator until reality looks like one more variation [38]. The third is to build physical structure into the model [39], as in the network that predicts satellite vibration from a few sweeps [8]. The physics-embedded predictor in this paper combines the first and the third.

All three depend on the use of the simulation. Data leakage has been found in 17 fields and has affected 294 papers [25], and 60 of 76 studies that claimed to outperform standard solvers for fluid equations used a weak baseline [26]. We take two precautions. The physics-embedded predictor uses equations that differ from those generating the data, and the simulator is checked on flights that played no part in setting its parameters.

# 3 Task and Data

## 3.1 Prediction task

The input is the entry state $x$: speed, flight-path angle, latitude, and heading at a fixed altitude. The output is the altitude history $h$, given at 64 equally spaced times ($K$) after that moment. We consider three vehicle classes: a lifting body (Class A), a winged vehicle (Class B), and a booster stage (Class C). Classes A and B are followed from 120 km and Class C from 80 km. A descent ends at 4, 25, and 10 km for the three classes, and the altitude is held constant afterwards. Errors are compared at the same second after entry. Section 7.2 examines an alternative.

Everything else that shapes the descent is hidden from the predictor. We group the hidden quantities into five factors: the flight plan, the ballistic coefficient, the lift-to-drag ratio, the air density, and the small difference between the measured and the true entry state. The flight plan is the set of commands that the vehicle is programmed to follow. For Classes A and B it consists of the drag levels that the guidance follows and the share of lift used at the start. For Class C it consists of the altitude, duration, and strength of the entry burn.

## 3.2 Public flight records

We use 16 descents whose altitude records are public (Table 1). They serve to keep the simulation realistic, and no conclusion is drawn about any particular vehicle. Flights are identified by codes. The 7 calibration flights set the centers of the simulator's parameters. The other 9 are held out and used only for checking. Within Class C the first four flights by launch date are used for calibration.

**Table 1.** Public flight records used in this study.

| Class | Vehicle type | Record | Calibration | Held out |
| --- | --- | --- | --- | --- |
| A | lifting body | position reports every 10–30 s, 120 to 4 km [40] | A1, A2 | A3 |
| B | winged vehicle | post-flight reconstruction every 2 s, 120 to 25 km [41, 42] | B1 | B2 |
| C | booster stage | altitude and speed shown in launch broadcasts, 80 to 10 km [43] | C1–C4 | C5–C11 |

## 3.3 Simulator

Each vehicle is modeled as a point mass above a rotating spherical Earth. The equations of motion are standard and are listed in Appendix B. They describe altitude, speed, flight-path angle, latitude, and heading under gravity, drag, and the share of lift that acts in the vertical plane, which the bank angle controls. At orbital speed the terms due to the Earth's rotation are comparable with the net vertical force on the vehicle, so they are kept.

Density follows the 1976 standard atmosphere [44] multiplied by a random coefficient that varies continuously with altitude, a kind of perturbation that global reference atmosphere models also provide [45]. Its standard deviation is set to 2% near the ground, 8% at 60 km, and 18% at 100 km. Classes A and B track a reference drag by changing the bank angle, the principle used in operational entry guidance [17]. Class C falls without thrust, fires its engines once, and falls again. During the burn, the deceleration due to thrust takes the place of drag.

For every simulated descent the hidden factors are drawn at random from fixed ranges (Appendix B). The centers of the ranges come from the 7 calibration flights, except for the lift-to-drag ratios and the initial share of lift in Class B, which are assumed. The widths are set by hand, mostly at 10% to 40% of the center, and are not fitted. More than 99.99% of the simulated descents reach the final altitude within the recorded time, and none is discarded.

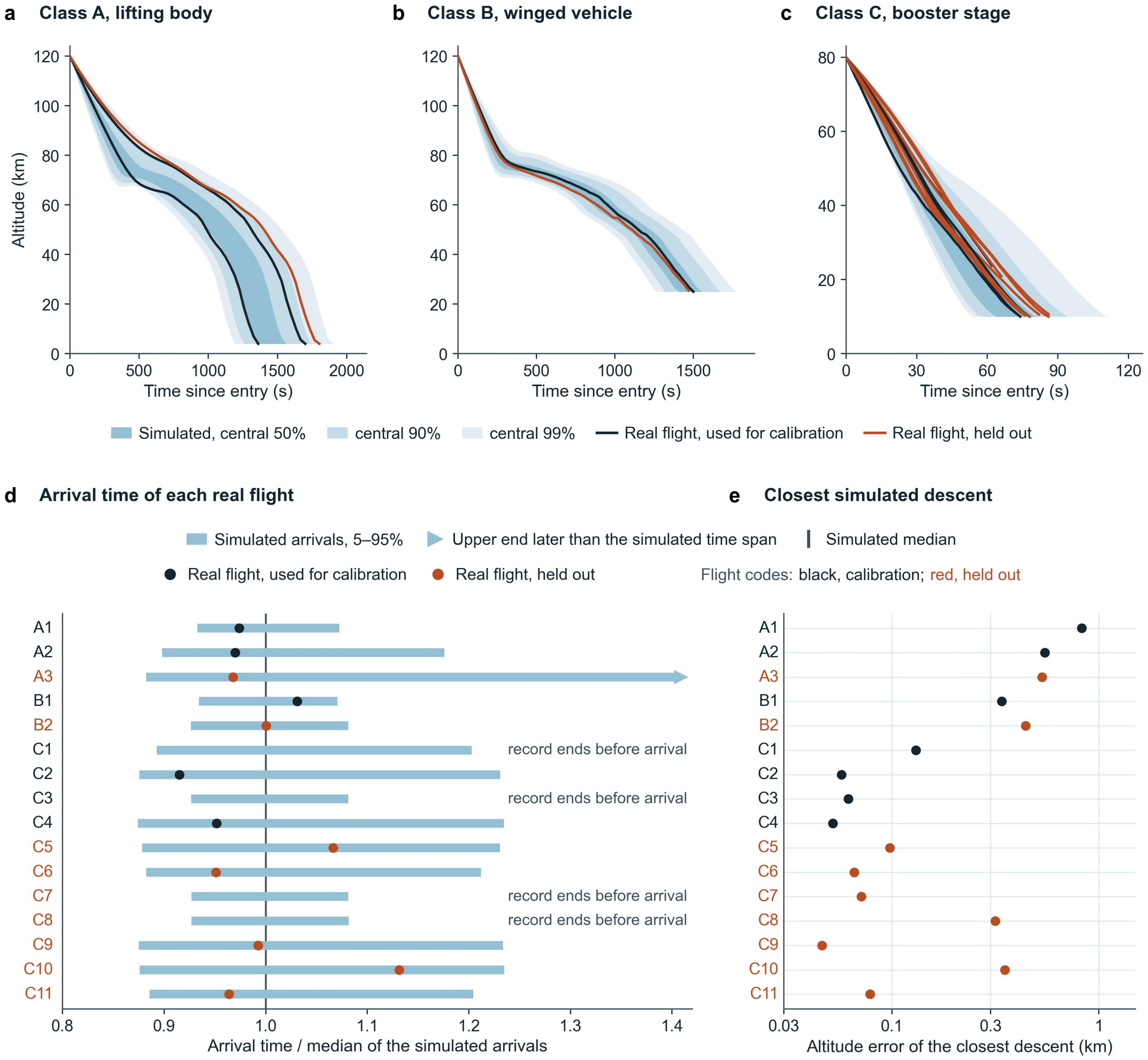

**Figure 1.** Real descents and the simulated families. Black marks flights used for calibration and red marks held-out flights. (a–c) Altitude after entry. Blue bands show the central 50%, 90%, and 99% of the simulated descents. (d) Arrival time of each flight (dots) divided by the median of the simulated arrivals from the same entry state (vertical line). Blue bars show the simulated 5–95% interval, and the arrow means that the interval extends beyond the simulated time span. Four records end before arrival. (e) Altitude error of the closest simulated descent.

## 3.4 Agreement with real flights

For each real flight we fix its entry state, add errors of the size expected for public data, draw 20,000 sets of hidden factors, and compare the simulated family with the recorded altitude at the same times (Figure 1). Measured as root-mean-square error, the closest simulated descent lies within 1 km of the record for all 16 flights and within 0.53 km for the 9 held-out flights. With an allowance of 0.1 km for reading errors, the records lie inside the simulated 90% range for 99% of the time on average in the held-out flights and for 90% in the calibration flights. The arrival time can be observed for 12 flights, and all 12 fall inside the simulated 5–95% interval. The simulator thus produces descents that resemble real ones, which is the condition for using it to compute an error limit.

# 4 Method

## 4.1 Error limit

Let $f(x)$ be a predicted altitude history, $m(x)$ the mean of all descents that share the entry state $x$, and $\|\cdot\|^2$ the mean square over the $K$ output times. The expected squared error separates into two parts,

$$\mathbb{E}\,\|h - f(x)\|^2 = \mathbb{E}\,\|h - m(x)\|^2 + \mathbb{E}\,\|f(x) - m(x)\|^2. \tag{1}$$

The first term is the mean conditional variance of the altitude history. It depends only on the information in the input, and its square root is the error limit $\varepsilon_{\text{lim}}$. No predictor with the same input can have a lower root-mean-square error, and $m(x)$ is the best possible prediction. The square root of the second term is the avoidable error $\varepsilon_{\text{av}}$, which comes from limited samples and from the algorithm.

This decomposition is classical [34]. A simulator makes both terms measurable. We draw 1,000 entry states and simulate 200 descents from each with independent hidden factors. The spread of these descents about their mean gives the limit, and the distance between a prediction and this mean gives the avoidable error (Appendix D). The main comparison in Section 6.1 scores all methods on the same 1,000 entry states and 200,000 descents.

## 4.2 Supplying one factor at a time

To quantify the value of a factor $F$, we let all descents from one entry state share the same value of $F$, draw the other factors independently, and recompute the limit. The share of the error variance that $F$ removes is

$$S_F = 1 - \frac{\mathbb{E}\,[\mathrm{Var}(h \mid x, F)]}{\mathbb{E}\,[\mathrm{Var}(h \mid x)]}. \tag{2}$$

This is a first-order sensitivity index [46, 47], with both variances taken conditional on the entry state and then averaged over entry states. Indices of this family are also used to rank process parameters in manufacturing [9]. As in a multiplexed assay [27], one channel is opened at a time while the rest stay as they were, so any change in the limit can be attributed to that factor. We also supply the factors cumulatively, starting with the flight plan and then adding the vehicle parameters, the air density, and the exact entry state.

## 4.3 Prediction methods

We compare one representative of each type of method instead of many variants of the same type (Table 2). The physics-embedded method first estimates effective parameters from the entry state and then computes the altitude with a simplified simulator. The simplified version has an exponential atmosphere with a single scale height, keeps latitude and heading at their entry values, and simplifies the variation of the aerodynamic coefficients along the descent. Its equations therefore differ from those that generate the data, as they would for a real vehicle. Most of the learning takes place on simplified simulations, and only a small network is then fitted to the training descents. This follows the reasoning behind simulation pre-training for laser welding [9] and physics-structured prediction of satellite vibration [8]. A version with identical equations is kept only to quantify the benefit of such a coincidence.

**Table 2.** Prediction methods, one for each type.

| Method | Type | Prediction of the altitude history |
| --- | --- | --- |
| Class mean | baseline | mean of the training descents, whatever the entry state |
| Ridge [48] | linear | linear map from the entry state with a quadratic penalty |
| k-NN [49] | neighbors | mean of the $k$ training descents with the closest entry states |
| Boosted trees [50] | tree ensemble | one ensemble for each of the first 10 principal components |
| MLP | neural network | three hidden layers of 256 units, all output times at once |
| DeepONet [51] | neural operator | one network reads the entry state, another reads time |
| Flow matching [52] | generative | mean of samples drawn in the space of 12 principal components |
| Physics, simplified [39] | physics-embedded | estimated effective parameters passed to simplified equations |
| Physics, matched | reference only | same, with the equations that generate the data |

# 5 Experimental Setup

## 5.1 Samples and repeats

For each class we generate 110,000 training descents, one per entry state. Training sets of 50 to 100,000 descents are drawn from this pool in eight sizes. Every set is divided 4:1 into a part for fitting and a part for validation, and the validation part is used only to choose the stopping point, the number of neighbors, or similar settings. The stated size counts both parts. Each size is repeated five times with different samples. From 10,000 descents onward the standard deviation across repeats is at most 0.017 km for every method.

## 5.2 Added factors

For the cumulative test, the supplied factors are appended to the model input. The models are refitted on 3,000 and on 100,000 descents, with three repeats each, and scored on 10,000 further descents. We also run the simplified equations directly with the known parameters and leave the unknown ones at their centers. This needs no training.

## 5.3 Real flights

The broadcasts of the Class C flights mark the ignition and shutdown of the entry burn, so three levels of information can be compared: entry state only, burn times known, and burn times and thrust known. The ignition altitude is not read from the altitude record. It is computed as an unpowered fall from the entry state to the time of ignition, which agrees with the smoothed record to within 0.15 km. The thrust level is inferred from the change in speed across the burn. The prediction for each flight is the mean of 6,000 simulated descents. In a second test, the methods of Table 2 are trained on 30,000 simulated descents and applied to the same flights, which they have never seen.

# 6 Results

## 6.1 Different algorithms converge to the same limit

We first test the role of the algorithm in the accuracy. Figure 2 shows the error of each method as the training set grows. With 100,000 descents, boosted trees, the MLP, DeepONet, flow matching, and the simplified physics method all lie within 5% of the error limit. DeepONet comes closest and exceeds it by 0.4% to 0.6%, so any further change of algorithm can lower the error by about 0.02 km at most. The k-NN method stays 5% to 10% above the limit and ridge regression 16% to 55%. The relation between entry state and descent is therefore nonlinear, but several standard methods can learn it.

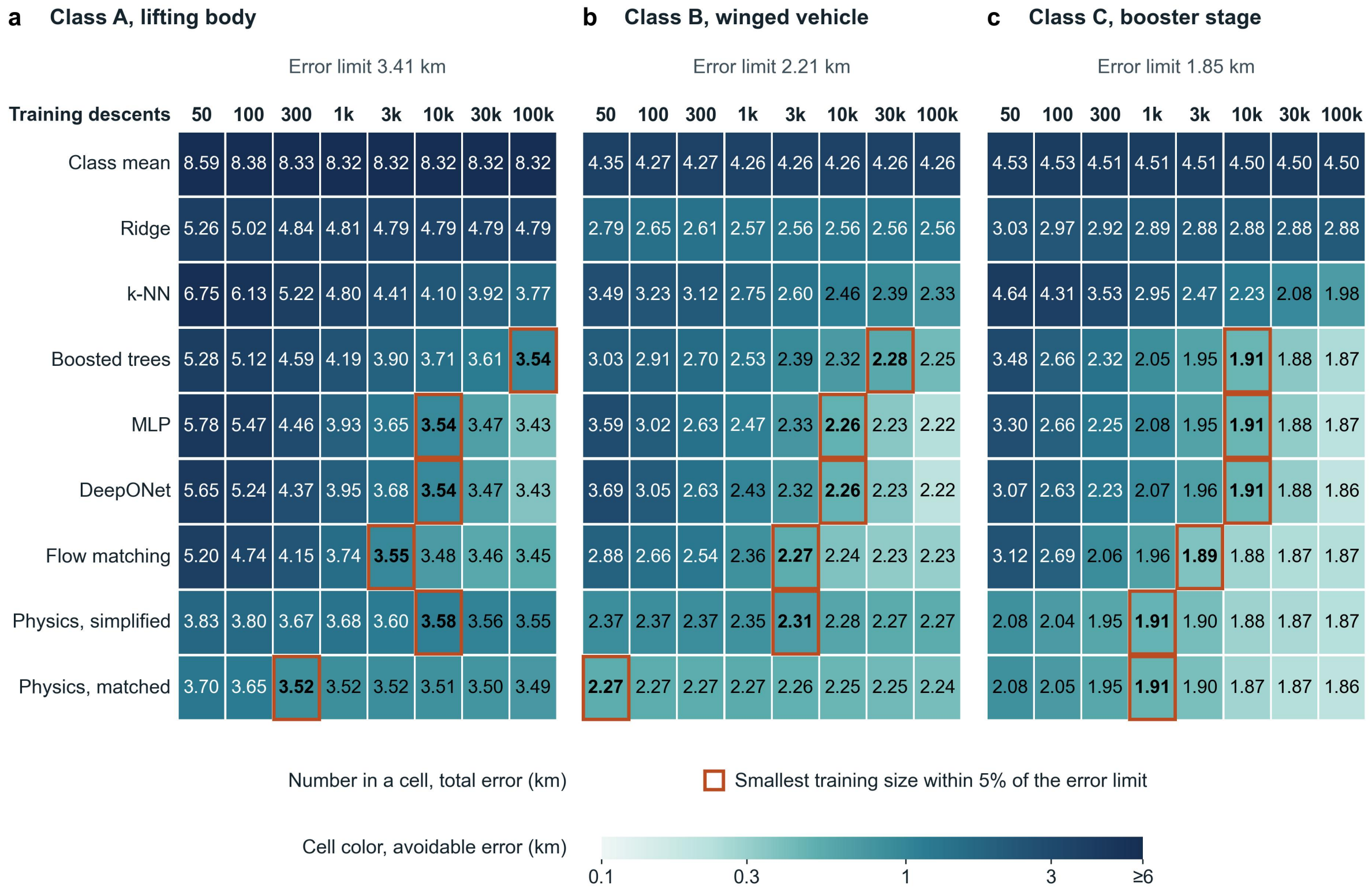

**Figure 2.** Error of each method as the training set grows. The number in a cell is the total error in km, and the color shows the avoidable part. The outlined cell marks the first size at which a method comes within 5% of the error limit. The last row uses the equations that generated the data and only measures the benefit of that coincidence.

At this stage a ranking carries little information. Among these five methods, the largest difference at 100,000 descents is 0.12 km in Class A, 0.05 km in Class B, and 0.01 km in Class C, and the lead of DeepONet over the MLP is only 0.002 to 0.004 km. All of them share an error of 1.9 to 3.4 km that is set by the input. Similar leveling has been seen in the diagnosis of deployment mechanisms, where a fine-tuned language model, a recurrent network, and a Transformer scored alike under sensor noise [7].

The choice of method does matter when training data are scarce. At 50 descents the physics-embedded method has errors of 3.83, 2.37, and 2.08 km, while the best of the other methods reaches 5.20, 2.79, and 3.03 km. Part of this advantage is prior information: its starting values come from the calibration flights, and its emulator was trained on 200,000 simplified simulations. A comparable benefit of physical structure with few measurements has been reported for satellite vibration tests [8]. Among the methods without physics, flow matching needs the fewest samples. It comes within 5% of the limit at 3,000 descents in all three classes, where it is level with the physics-embedded method. The MLP and DeepONet need 10,000 descents, and boosted trees need between 10,000 and 100,000.

If the physics-embedded method is given the exact equations behind the data, its error at up to 300 descents falls by a further 0.11 to 0.16 km in Classes A and B. This gain exists only because the equations coincide, and it should not be credited to the method.

With sufficient data, then, the algorithm is not the bottleneck. The remaining error must come from information omitted from the input.

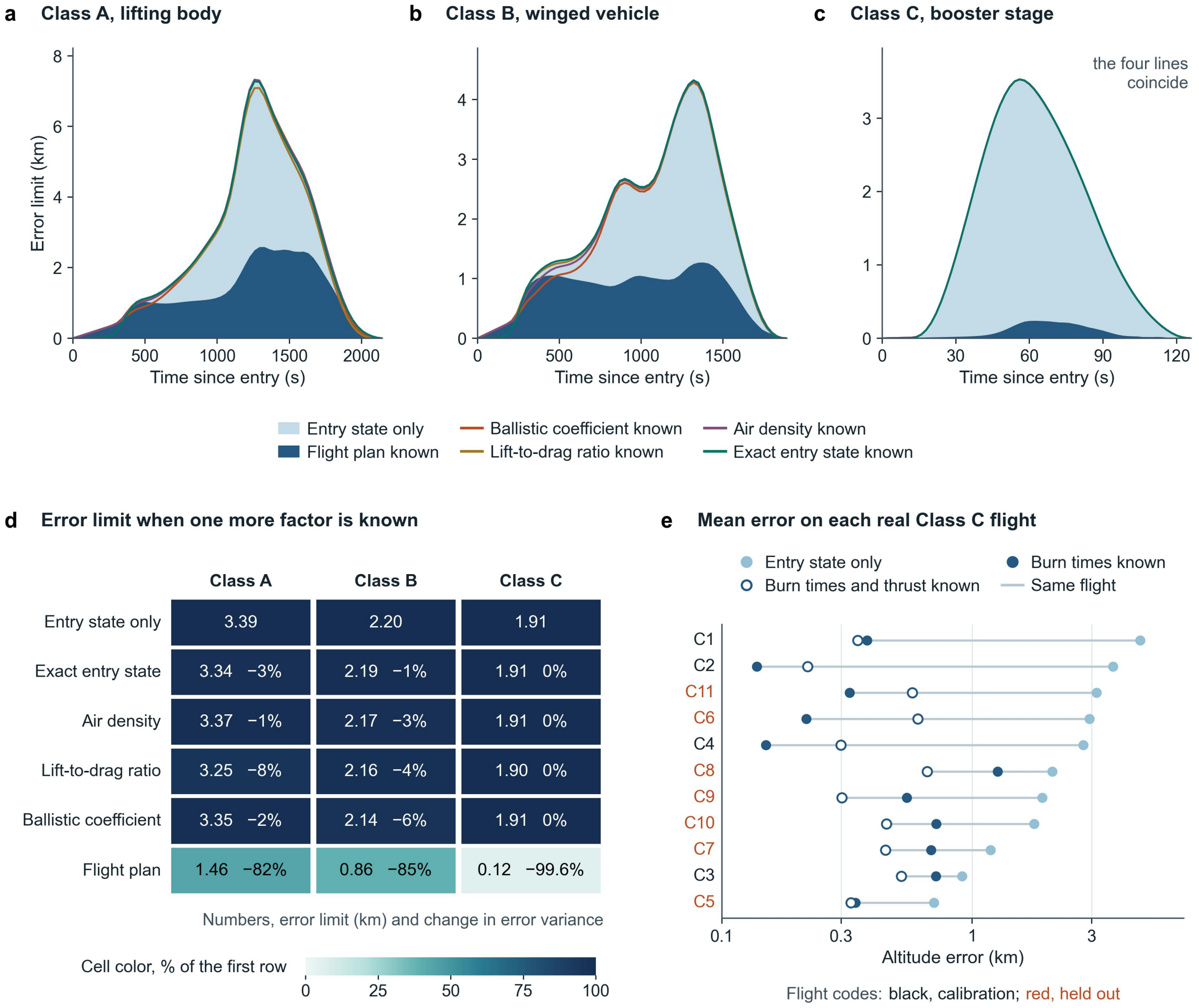

**Figure 3.** Contribution of each missing factor to the error limit. (a–c) Error limit over time. The light area is for the entry state only, the dark area for a known flight plan, and each colored line for one other known factor. (d) Error limit after one factor is supplied, with the change in error variance. The color is relative to the first row. (e) Mean error on the 11 real Class C flights. Light dots are for the entry state only, dark dots for known burn times, and open dots for known burn times and thrust; a thin line joins the values of one flight. Flight codes in black were used for calibration, and those in red are held out. Panels (a–d) use 600 entry states with 100 descents each, so the limits differ slightly from those in Figure 2.

## 6.2 The flight plan accounts for most of the limit

We next identify the omission responsible for the limit (Figure 3). Knowing the flight plan lowers the limit from 3.39 to 1.46 km in Class A, from 2.20 to 0.86 km in Class B, and from 1.91 to 0.12 km in Class C, which removes 82%, 85%, and 99.6% of the error variance. The ballistic coefficient removes 2%, 6%, and 0.1%. The lift-to-drag ratio removes at most 8%, and the air density and the exact entry state at most 3% each.

This gain far exceeds the gain from a change of algorithm. It amounts to 1.93, 1.34, and 1.79 km, compared with differences of 0.01 to 0.12 km between the five methods in Section 6.1.

The time histories show where the error arises. In Classes A and B the limit stays near or below 2 km for about the first 13 min and then climbs to 7.3 and 4.3 km. This is the period when some descents are nearly over while others are still high. Arrival times from the same entry state have a standard deviation of about 1 min. In Class C the limit is close to zero until the burn may begin and then rises to 3.5 km. With the flight plan known, the peaks drop to 2.6, 1.3, and 0.2 km. The limit is thus governed largely by one factor. If this factor is supplied, trained models should be able to use it, and differences between algorithms should reappear.

## 6.3 Algorithms separate once the missing factors are supplied

Figure 4 tests this expectation by adding the factors to the model input. Trained models do capture the gain. With the flight plan as an input and 100,000 descents, the best model reaches 1.47, 0.91, and 0.13 km, close to limits of 1.41, 0.88, and 0.12 km.

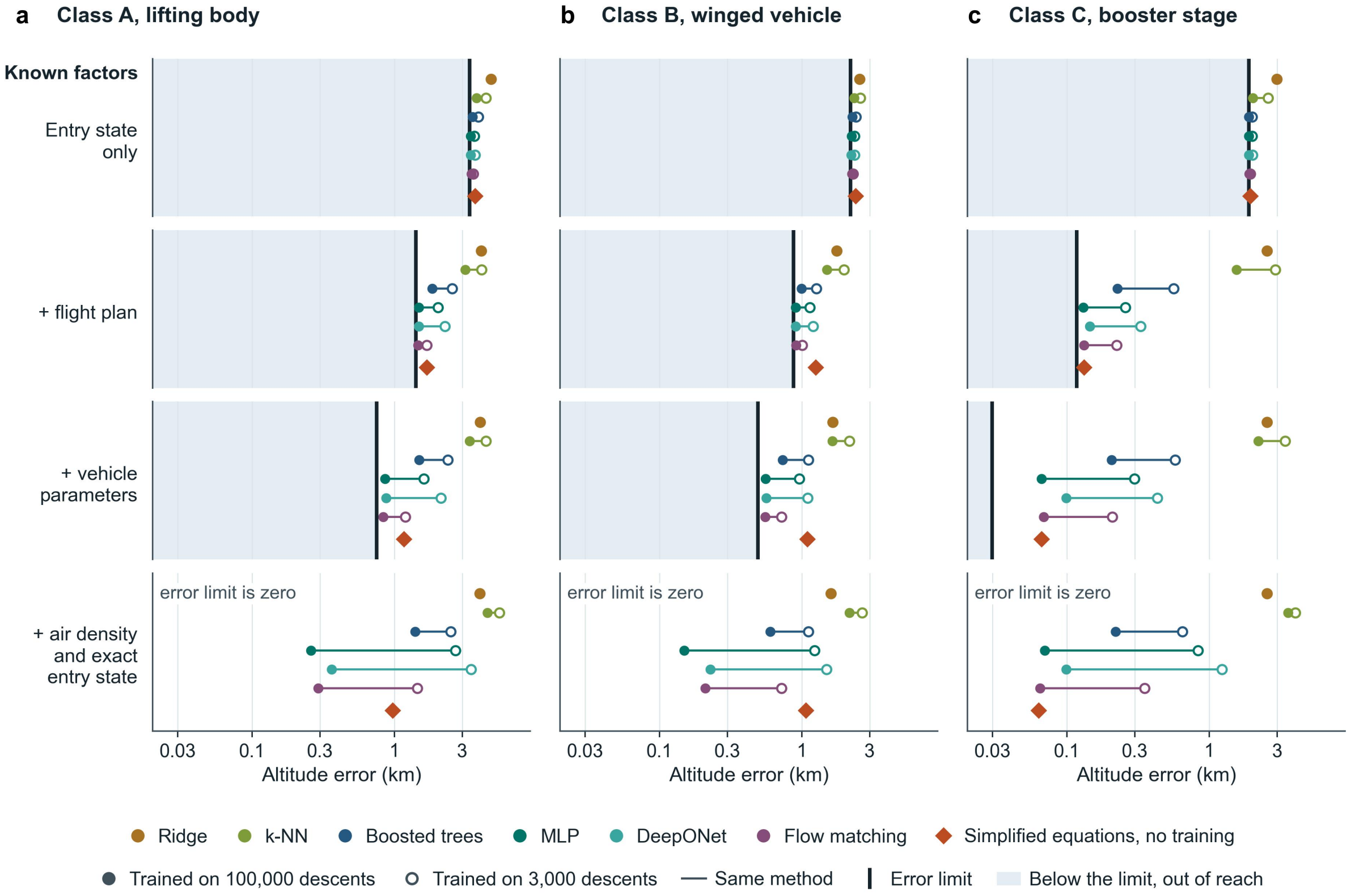

**Figure 4.** Methods separate once the factors are known. From top to bottom, each row adds a group of factors to the input. Filled circles are models trained on 100,000 descents and open circles on 3,000, joined by a thin line for the same method. Diamonds are the simplified equations run with the known parameters, which needs no training. The black line is the error limit, and the shaded area to its left cannot be reached by any method. In the last row every factor is known, and the limit is zero.

The differences between methods also change. With the entry state alone, all methods other than ridge regression lie within about 10% of one another. With the flight plan and the vehicle parameters known, the ratio between the largest and the smallest error among them rises to 4.0, 3.0, and 33 in the three classes. When every factor is known the descent is fully determined, the limit is zero, and the whole error is due to the algorithm and its samples. In Class A the MLP then reaches 0.26 km, boosted trees 1.40 km, and k-NN 4.51 km (Table C1). Even among boosted trees, the MLP, DeepONet, and flow matching, the ratios are 5.4, 4.0, and 3.4.

The error of k-NN first falls and then rises as factors are added, from 3.15 km with the flight plan to 4.51 km with all factors in Class A. A likely reason is that the density profile adds many inputs, and nearness in a space of many dimensions says less about similarity. The simplified equations level off near 1 km in Classes A and B, which is the price of their approximations, and a network trained on 100,000 descents goes below that. In Class C they are as accurate as the best network, at 0.06 km.

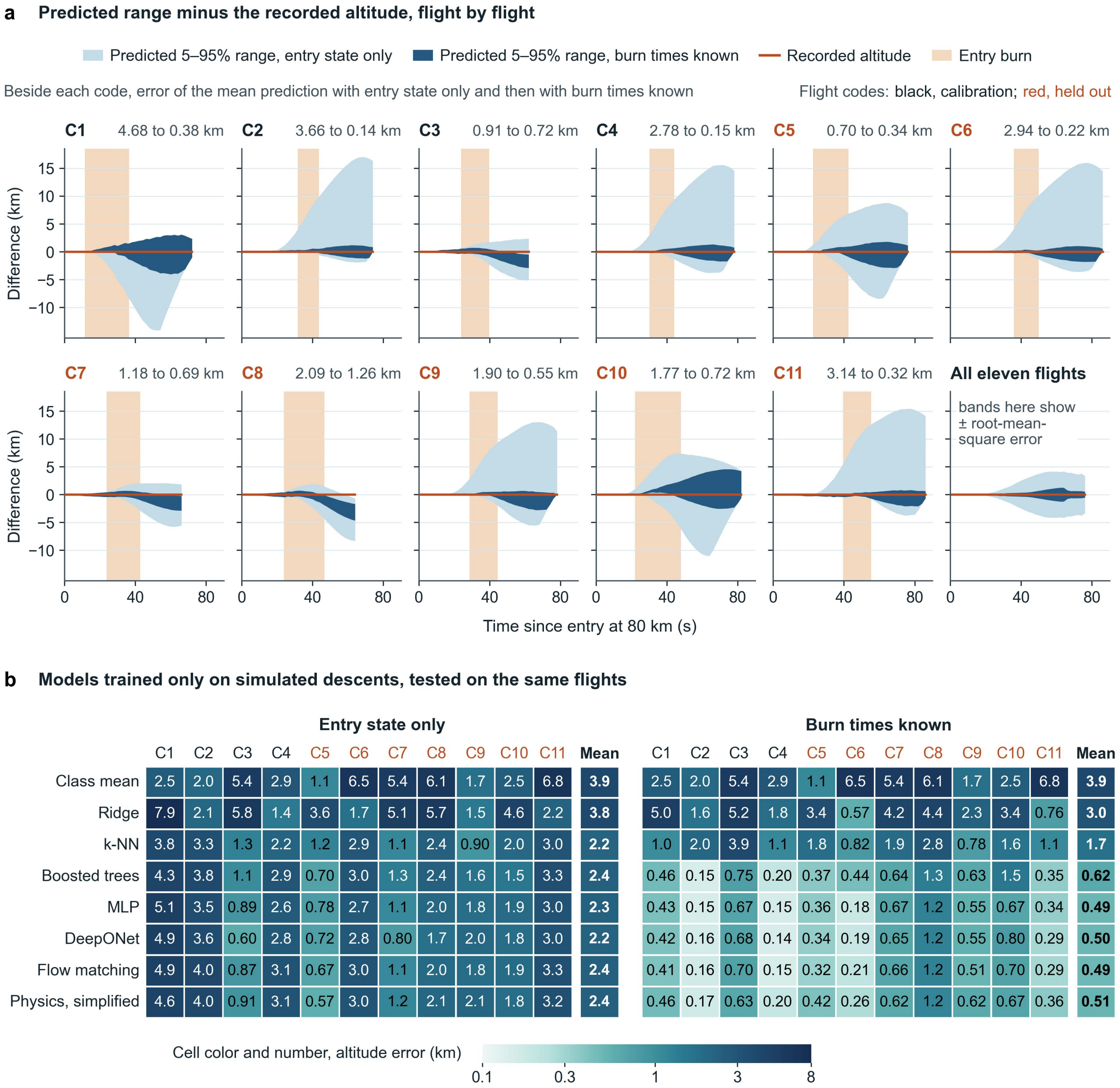

| | Entry state only | | | | | | | | | | | |
|---|---|---|---|---|---|---|---|---|---|---|---|---|
| | C1 | C2 | C3 | C4 | C5 | C6 | C7 | C8 | C9 | C10 | C11 | **Mean** |
| Class mean | 2.5 | 2.0 | 5.4 | 2.9 | 1.1 | 6.5 | 5.4 | 6.1 | 1.7 | 2.5 | 6.8 | **3.9** |
| Ridge | 7.9 | 2.1 | 5.8 | 1.4 | 3.6 | 1.7 | 5.1 | 5.7 | 1.5 | 4.6 | 2.2 | **3.8** |
| k-NN | 3.8 | 3.3 | 1.3 | 2.2 | 1.2 | 2.9 | 1.1 | 2.4 | 0.90 | 2.0 | 3.0 | **2.2** |
| Boosted trees | 4.3 | 3.8 | 1.1 | 2.9 | 0.70 | 3.0 | 1.3 | 2.4 | 1.6 | 1.5 | 3.3 | **2.4** |
| MLP | 5.1 | 3.5 | 0.89 | 2.6 | 0.78 | 2.7 | 1.1 | 2.0 | 1.8 | 1.9 | 3.0 | **2.3** |
| DeepONet | 4.9 | 3.6 | 0.60 | 2.8 | 0.72 | 2.8 | 0.80 | 1.7 | 2.0 | 1.8 | 3.0 | **2.2** |
| Flow matching | 4.9 | 4.0 | 0.87 | 3.1 | 0.67 | 3.0 | 1.1 | 2.0 | 1.8 | 1.9 | 3.3 | **2.4** |
| Physics, simplified | 4.6 | 4.0 | 0.91 | 3.1 | 0.57 | 3.0 | 1.2 | 2.1 | 2.1 | 1.8 | 3.2 | **2.4** |

| | Burn times known | | | | | | | | | | | |
|---|---|---|---|---|---|---|---|---|---|---|---|---|
| | C1 | C2 | C3 | C4 | C5 | C6 | C7 | C8 | C9 | C10 | C11 | **Mean** |
| Class mean | 2.5 | 2.0 | 5.4 | 2.9 | 1.1 | 6.5 | 5.4 | 6.1 | 1.7 | 2.5 | 6.8 | **3.9** |
| Ridge | 5.0 | 1.6 | 5.2 | 1.8 | 3.4 | 0.57 | 4.2 | 4.4 | 2.3 | 3.4 | 0.76 | **3.0** |
| k-NN | 1.0 | 2.0 | 3.9 | 1.1 | 1.8 | 0.82 | 1.9 | 2.8 | 0.78 | 1.6 | 1.1 | **1.7** |
| Boosted trees | 0.46 | 0.15 | 0.75 | 0.20 | 0.37 | 0.44 | 0.64 | 1.3 | 0.63 | 1.5 | 0.35 | **0.62** |
| MLP | 0.43 | 0.15 | 0.67 | 0.15 | 0.36 | 0.18 | 0.67 | 1.2 | 0.55 | 0.67 | 0.34 | **0.49** |
| DeepONet | 0.42 | 0.16 | 0.68 | 0.14 | 0.34 | 0.19 | 0.65 | 1.2 | 0.55 | 0.80 | 0.29 | **0.50** |
| Flow matching | 0.41 | 0.16 | 0.70 | 0.15 | 0.32 | 0.21 | 0.66 | 1.2 | 0.51 | 0.70 | 0.29 | **0.49** |
| Physics, simplified | 0.46 | 0.17 | 0.63 | 0.20 | 0.42 | 0.26 | 0.62 | 1.2 | 0.62 | 0.67 | 0.36 | **0.51** |

**Figure 5.** Eleven real Class C flights. (a) Predicted 5–95% range minus the recorded altitude, so that the record lies at zero. Light blue is for the entry state only and dark blue for known burn times. The orange strip marks the entry burn. The two numbers beside each flight code are the errors of the mean prediction in the two cases. The bands in the last panel show plus and minus the root-mean-square error over all flights. (b) Errors of models trained only on simulated descents, with the entry state only (left) and with known burn times (right). Flight codes in black were used for calibration, and those in red are held out.

Benchmarks that aim to rank algorithms are therefore more informative when these factors are known. With the entry state alone, the differences are masked by an error that all methods share. The results so far rest on simulation, and the next step is to test them on real flights.

## 6.4 Real booster flights reproduce the predicted gain

The 11 Class C flights allow the main result to be tested outside the simulation (Figure 5). With the entry state only, the predicted 5–95% range opens quickly around the burn and reaches a width of 7.5 to 19.5 km. With the burn times known it narrows to between 2.3 and 7.1 km. The error of the mean prediction falls from 2.34 to 0.50 km on average, and all 11 flights improve. This agrees with the simulation, in which knowing only the burn times lowers the Class C limit to 0.52 km. On the 7 held-out flights alone the error falls from 1.96 to 0.59 km.

Adding the thrust level lowers the average further, to 0.43 km, but the benefit is uneven. Seven flights improve, while four flights whose error was already 0.32 km or less become worse, by up to 0.4 km, and the median rises from 0.38 to 0.45 km. The recorded altitude then stays inside the simulated 90% range for only 72% of the time. At this level of accuracy, errors in the inferred thrust and effects that the simulator leaves out begin to show.

The three flights with the smallest relative improvement, C3, C7, and C8, are also the three that enter fastest, at 2.2 to 2.3 km/s. After engine shutdown their predicted altitude stays too low, by 1.6 to 3.2 km at the end of the record. Knowing the thrust reduces this gap to between 1.1 and 1.8 km. The rest may come from the aerodynamics at high speed, which the simulator describes in a simple way.

Models trained only on simulated descents behave in the same way (Figure 5b). The average error of boosted trees, the MLP, DeepONet, flow matching, and the physics-embedded method falls from 2.2–2.4 km to 0.49–0.62 km. The k-NN method and ridge regression make less use of the burn times and remain at 1.7 and 3.0 km. The gain thus comes from the information, and a sufficiently flexible model can use it even if it has never seen a real flight.

No flight plan is public for Classes A and B. Reading the plan back from the altitude record itself improves only 2 of the 5 flights, probably because the recovered values contain errors of their own. For these two classes the result rests on simulation.

# 7 Analysis

## 7.1 Mechanism of flight-plan dominance

The dominance of the flight plan follows from the way the vehicles are guided. A lifting vehicle that tracks a reference drag corrects by itself for errors in ballistic coefficient and density. At a given speed, drag depends only on the ratio of air density to ballistic coefficient, so a vehicle with a larger ballistic coefficient finds the same drag at a lower altitude, where the air is denser. With a value 25% above center, the simulated vehicle flies 1.7 km lower in Class A and 1.8 km lower in Class B, close to the 1.6 km expected for an exponential atmosphere (Eq. (B3)). It still arrives almost on time, with a shift of less than 10 s. The expectation stated in the introduction is thus borne out: feedback hides uncertain vehicle parameters here much as it does in shape memory alloy actuators [20].

The flight plan acts differently, because it changes the drag itself. The speed history then changes, and small differences in deceleration add up over the descent. Moving a single plan parameter to the edge of its range shifts the arrival by about 20 to 90 s. This explains the spread of about 1 min in arrival time and the large altitude errors late in the descent. The booster stage falls almost freely until ignition, for about a third of its descent, and drag slows it strongly after the burn. The timing and duration of the burn therefore determine almost everything that follows.

This also explains the different appearance of error budgets drawn up by designers. For a designer the plan is known, and density variations are a central concern [15, 16]. For an observer who lacks the plan, knowing the density removes at most 3% of the error variance.

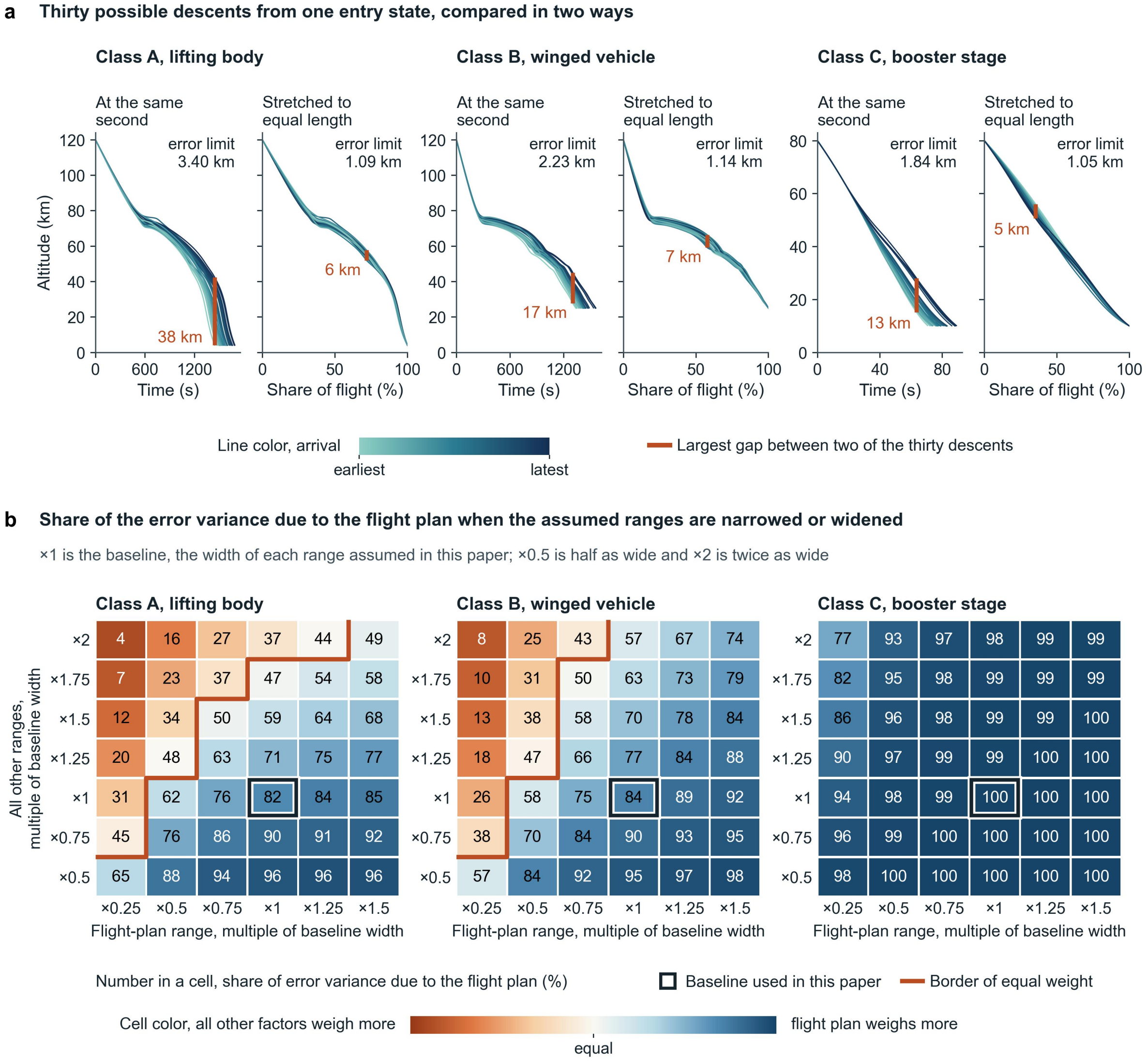

**Figure 6.** Two choices behind the numbers. (a) Thirty possible descents from one entry state, compared at the same second (left of each pair) and after each has been stretched to the same length (right). Line color runs from early to late arrival, and the red bar marks the largest gap between two descents. The error limit of the whole class is given in each corner. (b) Share of the error variance accounted for by the flight plan when the assumed ranges are made narrower or wider. The axes multiply the width of the ranges, and ×1 is the baseline of Table B1, marked by the black outline. In blue cells the flight plan weighs more, and in orange cells all other factors together weigh more. The red line is the border between them.

## 7.2 Effect of the scoring clock

Two choices could bias these conclusions: the clock on which altitudes are compared and the widths assumed for the hidden factors. Figure 6a examines the first with 30 possible descents from one entry state in each class. In Class A the first and the last arrival are about 4 min apart. At the same second, one descent can be close to the ground while another is still high, and the two differ by up to 38 km. When every descent is stretched to the same length, the largest gap shrinks to 6 km and the error limit of the class falls from 3.40 to 1.09 km. The limits for Classes B and C fall from 2.23 to 1.14 km and from 1.84 to 1.05 km.

No prediction has become better in the process. The timing error has only been left out of the score, and stretching a curve requires the arrival time, which is not known in advance. Loads and landing area depend on when a given altitude is reached, so we score at the same second. Studies that prefer stretched time can report the error in arrival time alongside.

## 7.3 Sensitivity to the assumed parameter ranges

The second choice is the assumed range of variation of the hidden factors. Figure 6b repeats the analysis for 42 combinations. The horizontal axis multiplies the width of the flight-plan ranges, and the vertical axis multiplies the width of all other ranges together. At ×1 the ranges are those of Table B1. At ×0.5 every range is half as wide, so that ±15% becomes ±7.5%, and at ×2 it is twice as wide. The centers do not move. Each cell gives the share of the error variance that the flight plan accounts for.

At the baseline the flight plan accounts for 82% in Class A and 84% in Class B, and all other factors together for 15% and 14%. In Class A the two sides become equal when the other ranges are made about 1.8 times as wide, or when the flight-plan ranges shrink to about 40% of their width. In Class B the flight plan still accounts for 57% when the other ranges are doubled, and equality requires its own ranges to shrink to about 40%. In Class C the flight plan leads in all 42 combinations, with a share of at least 77%. The conclusion therefore holds over a wide span of assumptions, and the figure shows where it would change.

The limit itself is nearly proportional to the ranges. Halving all of them lowers it to 1.82, 1.16, and 0.92 km.

## 7.4 Consequences for practice

The three classes differ in aerodynamics, and their descents last from little more than one minute to nearly half an hour, yet the answer is the same: with the entry state alone, accuracy is set by the input. A user who needs a smaller error should first try to obtain the guidance targets or the burn schedule, before turning to a larger network. A parallel recommendation has been made for distillation, where checking the yield of usable training rationales is advised before ranking teachers by accuracy [7].

When the plan cannot be obtained, it may still be inferred from measurements made early in the descent. Work on new sensors shows the gain from well-placed channels. Arrays mounted where the relevant motion occurs let networks separate eight emotion categories with 99.13% accuracy [10] and 13 terrain conditions with 93.1% accuracy [11]. For reentry, the corresponding signals are the deceleration at the start of drag tracking and the moment of ignition.

Four recommendations follow.

- Report the error limit next to the error of each method. A ranking of methods that are all close to the limit carries little information.
- Score altitude at the same second, or report the error in arrival time separately.
- With a few hundred descents, prefer a physics-embedded method. From about 3,000 onward flow matching does as well, and from about 10,000 a plain network comes within 0.03 km of it or better.

- Check a simulator against real flights before using it to compare methods.

## 8 Limitations

- **Scope.** The study covers altitude. Landing position, loads, and heat flux are not examined.
- **Guidance model.** The form of the guidance law was settled after looking at all public flights, and only the parameter centers come strictly from the calibration flights. The check on held-out flights is therefore not fully blind.
- **Plan and entry state.** The simulation draws the flight plan independently of the entry state. In real missions the burn is planned with the speed in mind, so the entry state may already carry some information about the plan. The real limit may then be lower than the one computed here.
- **Data quality.** The position reports for Class A are 10 to 30 s apart, which makes the entry speed and angle less certain. Over all 16 flights the records stay inside the simulated 90% range for 95% of the time, so the assumed ranges may be slightly wide and the limits slightly high.
- **Number of flights.** Sixteen public flights do not represent all missions, and the test on real flights covers the booster class only.

## 9 Conclusions

When only the entry state is known, the accuracy of a predicted reentry descent is limited by information. A simulator checked against 16 public flights places the lowest reachable error at 3.41, 2.21, and 1.85 km for three classes of vehicle, and five algorithms of very different types come within 5% of these values. Most of the limit has a single source. Supplying the flight plan lowers it to 1.46, 0.86, and 0.12 km. In the lifting classes, feedback guidance absorbs uncertainty in the vehicle and the atmosphere but passes the plan directly into the speed history; in the booster stage, the burn fixes most of what follows. Eleven real booster flights behave as the simulation predicts, with the mean error falling from 2.34 to 0.50 km once the burn times are known.

Two directions follow. One is to estimate the flight plan from the first part of a descent, which would turn the largest unknown into a measurable quantity. The other is to extend the error limit to landing position, loads, and heating, where the same separation of missing information from model error can guide the design of future predictors.

## Reproducibility

The simulator and the training scripts are available at https://atomgit.com/sunhaha1007/reentry-error-limit. The table of 16 flight records and the result files behind every number and figure are available from the corresponding author upon reasonable request. The original flight records are public, and their sources are cited in Table 1.

# Appendix A. Nomenclature

**Table A1.** Terms and symbols used in this paper.

| Term | Meaning |
| --- | --- |
| Entry state, $x$ | speed, flight-path angle, latitude, and heading at 120 km (Classes A and B) or 80 km (Class C) |
| Altitude history, $h$ | altitude at 64 equally spaced times after entry |
| Flight plan | drag levels followed by the guidance and the initial share of lift (Classes A and B); altitude, duration, and strength of the entry burn (Class C) |
| Error limit, $\varepsilon_{\mathrm{lim}}$ | lowest root-mean-square error that any predictor with the same input can reach |
| Avoidable error, $\varepsilon_{\mathrm{av}}$ | the part of the error that comes from limited samples and from the algorithm |
| Held-out flight | real flight that played no part in setting the simulator's parameters |
| $V,\ \gamma,\ \phi,\ \psi$ | speed, flight-path angle, latitude, heading (clockwise from north) |
| $D,\ \rho$ | drag deceleration, air density |
| $\beta,\ \eta$ | ballistic coefficient, lift-to-drag ratio |
| $u$ | share of lift acting in the vertical plane |
| $r,\ g,\ \omega$ | distance from the Earth's center, gravitational acceleration, rotation rate of the Earth |
| $m(x)$ | conditional mean of the altitude history given the entry state |
| $S_F$ | share of the error variance removed by knowing factor $F$ |
| $H$ | scale height of the atmosphere |
| MLP, k-NN | multilayer perceptron, $k$ nearest neighbors |

# Appendix B. Simulation Settings

**Equations of motion.** With altitude $h$, speed $V$, flight-path angle $\gamma$, latitude $\phi$, heading $\psi$ measured clockwise from north, and distance $r$ from the Earth's center, the equations are

$$
\begin{aligned}
\dot{h} &= V \sin\gamma, \\
\dot{V} &= -D - g \sin\gamma + \omega^2 r \cos\phi \, (\sin\gamma \cos\phi - \cos\gamma \sin\phi \cos\psi), \\
V\dot{\gamma} &= u\eta D - \left(g - \frac{V^2}{r}\right) \cos\gamma + 2\omega V \cos\phi \sin\psi \\
&\quad + \omega^2 r \cos\phi \, (\cos\gamma \cos\phi + \sin\gamma \sin\phi \cos\psi), \\
\dot{\phi} &= \frac{V}{r} \cos\gamma \cos\psi, \\
\dot{\psi} &= \frac{V}{r} \cos\gamma \sin\psi \tan\phi - 2\omega \, (\tan\gamma \cos\phi \cos\psi - \sin\phi) + \frac{\omega^2 r \sin\phi \cos\phi \sin\psi}{V \cos\gamma}.
\end{aligned}
\tag{B1}
$$

Here $D = \rho V^2/(2\beta)$ is the drag deceleration, $\rho$ the air density, $\beta$ the ballistic coefficient, $\eta$ the lift-to-drag ratio, $u$ the share of lift that acts in the vertical plane, $g$ the gravitational acceleration, and $\omega$ the rotation rate of the Earth. Longitude does not enter the equations and is not integrated. The sideways part of the lift is left out of the heading equation, on the assumption that successive bank reversals largely cancel its effect. During the entry burn of Class C, the deceleration due to thrust replaces $D$ in the equation for $\dot{V}$, while the lift term keeps the aerodynamic drag.

**Guidance.** Classes A and B follow a reference drag that depends on speed,

$$
\begin{aligned}
D_{\text{ref}} &= \min\left(\frac{a_n}{k},\, D_c\right) \quad \text{for Class A}, \\
D_{\text{ref}} &= \min\left[D_7 \left(\frac{V_7}{V}\right)^{4.1},\, s(V)\, D_c\right] \quad \text{for Class B}.
\end{aligned}
\tag{B2}
$$

Here $a_n = g - V^2/r - 2\omega V \cos\phi \sin\psi$ is the net downward acceleration, kept above 0.05 $m/s^2$, $k$ the vertical lift-to-drag ratio planned for the glide, $D_c$ the constant drag, and $D_7$ the drag at $V_7$ = 7 km/s. The function $s$ rises linearly from 0.62 at 1,500 m/s to 1 at 3,100 m/s and is constant outside this interval. The share of lift $u$ is computed from the climb rate that keeps the vehicle on the reference, with feedback on the errors in drag and climb rate, and follows the command with a lag of 6 s. It is limited to 0.30–0.95 in Class A and 0.17–0.98 in Class B.

**Altitude shift.** In an exponential atmosphere with scale height $H$, density and ballistic coefficient enter the drag only through $\rho/\beta$. When the ballistic coefficient changes from $\beta_0$ to $\beta_1$, the same drag at the same speed is found at an altitude that differs by

$$
\Delta h = -H \ln \frac{\beta_1}{\beta_0}. \tag{B3}
$$

With $H$ = 7.1 km and a ratio of 1.25 this gives a shift of 1.6 km downward.

**Ranges.** Table B1 lists the ranges of the hidden factors. They are settings that represent a class of vehicle. Values are drawn uniformly within the stated range, except for the air density and the entry-state error, which are normally distributed, and the burn duration. The duration is 16.75 s at the central ignition altitude, rises by 0.675 s per kilometer of ignition altitude, has a random part with a standard deviation of 2.5 s, and is limited to 8–29 s. Table B2 lists the sampling of entry states and the integration of the equations.

**Table B1.** Hidden factors and their ranges.

| Factor | Class A | Class B | Class C |
| --- | --- | --- | --- |
| Flight plan | vertical lift-to-drag ratio in the glide: 0.56 ± 15%<br>constant drag: 13.8 $m/s^2$ ± 15%<br>initial share of lift: 0.44 ± 40% | drag at 7 km/s: 2.71 $m/s^2$ ± 15%<br>constant drag: 10.0 $m/s^2$ ± 10%<br>initial share of lift: 0.85 ± 15% | ignition altitude: 55.1 ± 11 km<br>burn duration: about 17 s<br>thrust deceleration: 35.2 $m/s^2$ ± 15% |
| Ballistic coefficient | 600 $kg/m^2$ ± 25% | 495 $kg/m^2$ ± 25%, rising to 3.8 times ± 20% at low speed | 1,580 $kg/m^2$ ± 15%, varying with Mach number |
| Lift-to-drag ratio | 0.70 ± 15% | 1.08 ± 10%, rising by up to 70% at low speed | 0.08 ± 0.12 |
| Air density | random coefficient with a standard deviation of 2% near the ground, 8% at 60 km, and 18% at 100 km | same | same |
| Entry-state error | speed: 1 m/s<br>flight-path angle: 0.01°<br>(one standard deviation) | same | same |

**Table B2.** Entry states and numerical settings.

| Quantity | Class A | Class B | Class C |
| --- | --- | --- | --- |
| Highest point before entry | 190–290 km | 260–420 km | 100–175 km |
| Lowest point of the orbit | −15 to 73.5 km | −10 to 50 km | not used |
| Horizontal speed at that point | set by the orbit | set by the orbit | 200–2,300 m/s |
| Orbital inclination or latitude | inclination 26–55° | inclination 28.4–57° | latitude 27–36° |
| Integration step | 2 s | 2 s | 0.25 s |
| Spacing of the 64 output times | 34 s | 30 s | 2 s |

# Appendix C. Detailed Results

Table C1 gives the values behind Figure 4, and Table C2 those behind Figure 3e and Figure 5a. The 95% intervals of the error limits, obtained by resampling the entry states, are 3.38–3.44, 2.20–2.22, and 1.80–1.91 km for Classes A, B, and C. With the flight plan known they are 1.40–1.51, 0.84–0.87, and 0.11–0.12 km.

**Table C1.** Altitude error (km) as factors are added to the input. Trained methods use 100,000 descents, and the values are means of three repeats. The simplified equations are run with the known parameters and need no training.

| Class | Known factors | Limit | Ridge | k-NN | Trees | MLP | DeepONet | Flow | Simplified equations |
|---|---|---|---|---|---|---|---|---|---|
| A | entry state only | 3.39 | 4.77 | 3.79 | 3.55 | 3.44 | 3.44 | 3.49 | 3.69 |
| | + flight plan | 1.41 | 4.08 | 3.15 | 1.84 | 1.49 | 1.49 | 1.47 | 1.69 |
| | + vehicle parameters | 0.75 | 4.00 | 3.37 | 1.50 | 0.86 | 0.88 | 0.83 | 1.17 |
| | + density and exact state | 0.00 | 3.97 | 4.51 | 1.40 | 0.26 | 0.36 | 0.29 | 0.97 |
| B | entry state only | 2.21 | 2.55 | 2.33 | 2.26 | 2.23 | 2.23 | 2.26 | 2.40 |
| | + flight plan | 0.88 | 1.75 | 1.50 | 1.00 | 0.91 | 0.91 | 0.91 | 1.25 |
| | + vehicle parameters | 0.49 | 1.64 | 1.64 | 0.74 | 0.56 | 0.56 | 0.55 | 1.10 |
| | + density and exact state | 0.00 | 1.59 | 2.16 | 0.60 | 0.15 | 0.23 | 0.21 | 1.07 |
| C | entry state only | 1.90 | 2.97 | 2.03 | 1.90 | 1.90 | 1.90 | 1.92 | 1.94 |
| | + flight plan | 0.12 | 2.54 | 1.55 | 0.23 | 0.13 | 0.15 | 0.13 | 0.13 |
| | + vehicle parameters | 0.03 | 2.54 | 2.21 | 0.21 | 0.07 | 0.10 | 0.07 | 0.07 |
| | + density and exact state | 0.00 | 2.54 | 3.57 | 0.22 | 0.07 | 0.10 | 0.06 | 0.06 |

**Table C2.** Real Class C flights. Errors are root-mean-square differences (km) between the mean prediction and the recorded altitude.

| Flight | Role | Entry speed (m/s) | Entry state only | Burn times known | Burn times and thrust known |
|---|---|---|---|---|---|
| C1 | calibration | 1,303 | 4.68 | 0.38 | 0.35 |
| C2 | calibration | 994 | 3.66 | 0.14 | 0.22 |
| C3 | calibration | 2,306 | 0.91 | 0.72 | 0.52 |
| C4 | calibration | 971 | 2.78 | 0.15 | 0.30 |
| C5 | held out | 1,087 | 0.70 | 0.34 | 0.33 |
| C6 | held out | 963 | 2.94 | 0.22 | 0.61 |
| C7 | held out | 2,228 | 1.18 | 0.69 | 0.45 |
| C8 | held out | 2,218 | 2.09 | 1.26 | 0.66 |
| C9 | held out | 1,011 | 1.90 | 0.55 | 0.30 |
| C10 | held out | 1,054 | 1.77 | 0.72 | 0.46 |
| C11 | held out | 981 | 3.14 | 0.32 | 0.58 |
| Mean of all 11 flights | | | 2.34 | 0.50 | 0.43 |
| Mean of the 7 held-out flights | | | 1.96 | 0.59 | 0.48 |

# Appendix D. Implementation Details

**Estimators.** Let $h_{ij}$ be the $j$-th of $M$ descents simulated from entry state $i$, with $i$ running from 1 to $N$, and $\bar{h}_i$ the mean over $j$. The error limit is estimated without bias by

$$\hat{\varepsilon}_{\mathrm{lim}}^{2} = \frac{1}{N}\sum_{i=1}^{N}\frac{1}{M-1}\sum_{j=1}^{M}\left\|h_{ij}-\bar{h}_i\right\|^2. \tag{D1}$$

The mean $\bar{h}_i$ is itself uncertain because $M$ is finite. Its variance is subtracted from the avoidable error,

$$\hat{\varepsilon}_{\mathrm{av}}^2 = \frac{1}{N}\sum_{i=1}^{N} \left\| f(x_i) - \bar{h}_i \right\|^2 - \frac{\hat{\varepsilon}_{\mathrm{lim}}^2}{M}. \tag{D2}$$

The main comparison uses $N = 1{,}000$ and $M = 200$, and the total error follows from Eq. (1).

**Integration.** The equations of motion are integrated with a fourth-order Runge–Kutta scheme, and guidance commands are updated at every step.

**Training.** The MLP, DeepONet, and flow matching use the AdamW optimizer with a cosine schedule and keep the weights of the best validation check. In DeepONet the network that reads the entry state has two hidden layers of 256 units and the one that reads time has two of 128. Flow matching uses three hidden layers of 256 units and averages 64 samples in Figure 2, 32 in Figure 4, and 256 in Figure 5b. For boosted trees, early stopping is applied to each principal component separately. The simplified simulator inside the physics-embedded method is replaced by a differentiable emulator trained on 200,000 simplified descents, which reproduces it to within 0.04–0.16 km. A small network then estimates the effective parameters, starting from the centers in Table B1. When the burn times are known, Figure 5b uses the simplified equations directly.

**Real flights.** The post-flight reconstructions for Class B were read from scanned reports by text recognition, and 780 and 543 rows remain after obvious reading errors are removed. For Class C, the speed and altitude shown on screen are reduced to one value per second by taking the median.

**Figure 6.** Panel (a) uses the entry state whose spread is closest to the class average, and the limits in its corners come from 300 entry states with 100 descents each. Each cell of panel (b) uses 300 entry states with 64 descents each. All cells share the same random numbers, so only the width of the ranges changes from cell to cell.